\documentclass[11pt,a4paper]{article}

\usepackage[utf8]{inputenc}
\usepackage[T1]{fontenc}
\usepackage{lmodern}
\usepackage{microtype}

\usepackage{amsmath,amssymb,amsfonts,amsthm}
\usepackage{mathtools}
\usepackage{mathrsfs}
\usepackage{bm}

\usepackage{graphicx}
\usepackage{float}
\usepackage{subcaption}
\usepackage{booktabs}
\usepackage{multirow}

\usepackage{algorithm}
\usepackage{algpseudocode}

\usepackage{enumitem}

\usepackage[a4paper,margin=2.5cm]{geometry}

\usepackage{fancyhdr}
\usepackage{lastpage}

\usepackage{xcolor}
\usepackage[hidelinks]{hyperref}
\usepackage[nameinlink,noabbrev]{cleveref}

\newtheoremstyle{articlethm}
{8pt}
{8pt}
{\itshape}
{}
{\bfseries}
{.}
{0.5em}
{}

\newtheoremstyle{articledef}
{8pt}
{8pt}
{\normalfont}
{}
{\bfseries}
{.}
{0.5em}
{}

\theoremstyle{articlethm}

\newtheorem{theorem}{Theorem}
\newtheorem{lemma}[theorem]{Lemma}

\newtheorem{statement}[theorem]{Statement}

\theoremstyle{articledef}

\newtheorem{problem}[theorem]{Problem}

\theoremstyle{remark}

\newcommand{\orcid}[1]{%
\href{https://orcid.org/#1}{%
\textcolor{green!50!black}{\textsf{[ORCID]}}%
}}

\title{
\vspace{-1cm}
\Large\bfseries
Optimal coverage of outdoor events using aerial robots
}

\author{
O. Aichholzer\,\orcid{0000-0002-2364-0583}$^{1}$%
\\
\small oswin.aichholzer@tugraz.at
\and
L.E. Caraballo\,\orcid{0000-0002-6847-4283}$^{2}$
\\
\small lcaraballo@us.es
\and
 J.M. D\'iaz-B\'a\~nez\,\orcid{0000-0002-4031-4309}$^{2}$
\\
\small dbanez@us.es
\and
R. Fabila-Monroy\,\orcid{0000-0002-2517-0298}$^{3}$
\\
\small ruyfabila@gmail.com
\and
 I. Parada\,\orcid{0000-0003-3147-0083}$^{4}$
\\
\small irene.parada@upc.edu
\and
I. Ventura\,\orcid{0000-0003-1217-3913}$^{2}$
\thanks{Corresponding author: iventura@us.es.}
\\
\small iventura@us.es
\and
 B. Vogtenhuber\,\orcid{0000-0002-7166-4467}$^{1}$
\\
\small birgit.vogtenhuber@tugraz.at
}

\date{}

\begin{document}

\maketitle

\begingroup
\renewcommand{\thefootnote}{}
\footnotetext{L.E. Caraballo, J.M. D\'iaz-B\'a\~nez and I. Ventura were partially supported by grants PID2020-114154RB-I00 and TED2021-129182B-19
I00 funded by MCIN/AEI/10.13039/501100011033 and the European Union 	NextGenerationEU/\-PRTR. \\
      I. Parada is a Serra H\'unter Fellow. Partially supported by grant PID2023-150725NB-I00 funded by 
MICIU/AEI/10.13039/501100011033. \\
B. Vogtenhuber was partially supported by the FWF within the collaborative D-A-CH project \emph{Arrangements and Drawings} as FWF project I 3340-N35.}
\endgroup

\vspace{-0.5cm}

\begin{center}
\small
$^{1}$  TU Graz, Graz, Austria\\
$^{2}$    University of Seville, Sevilla, Spain \\
$^{3}$	Cinvestav, Ciudad de M\'exico, M\'exico \\
$^{4}$ Universitat Polit\`{e}cnica de Catalunya, Barcelona, Spain
\end{center}

\vspace{0.4cm}


\begin{abstract}

Task allocation is an important aspect of many multi-robot systems. 
In this paper, we consider a new task allocation problem that appears in multi-robot aerial cinematography. The main goal is to distribute a set of tasks (shooting actions) among the team members  optimizing a certain objective function.
The tasks are given as sequences of waypoints with associated time intervals (scenes).
We prove that the task allocation problem maximizing the total filmed time by $k$ aerial robots (drones) can be solved in polynomial time when the drones do not require battery recharge.
We also consider the case of a single drone with limited battery capacity that requires periodic returns to a static base station. For this scenario, we present a polynomial-time solution. In contrast, the general constrained version involving $k$ drones with limited battery endurance has recently been shown to be NP-hard.

\end{abstract}



\vspace{0.15cm}


\vspace{0.15cm}




\section{Introduction}

	In the last twenty years, the use of aerial robots and aerial multi-robot systems in monitoring, surveillance, delivery of goods, network coverage, etc., has brought several challenges that have attracted the attention of both robotics and mathematical research communities \cite{uavSurveyCivilApp,jones2023path}. For example, the Vehicle Routing Problem (VRP) and Traveling Salesman Problem (TSP), are classical problems in the operational research area that have got renewed attention with these applications: see  \cite{adbelhafiz2010vehicle} for a survey on VRP instances with applications to multi-objective unmanned aerial vehicle operations and \cite{agatz2018optimization} for studies on both problems in commercial scenarios that consider a combination of trucks and drones to perform the so-called last-mile delivery. 
	In addition, task allocation problems have been widely addressed in the interplay of aerial robotics and operational research.
	See \cite{nunes2017} for a review of multi-robot task allocation.

	The problems studied in this paper are inspired by the use of unmanned aerial vehicles (drones, also called Unmanned Aerial Vehicles,  UAVs) 
	for autonomous cinematography planning, aimed at filming outdoor events (e.g., sport events such as cycling). 
	Drones are ideal for covering outdoor events in large spaces as they do not require the existence of previous infrastructure and can operate in places of difficult access. 
	The input is provided by the media production director, who specifies multiple shots that should be executed to film different scenes of the event. These are basically time intervals associated to waypoints on the terrain. Each shot may require one or multiple cameras, but in the end, all information can be translated into a set of filming tasks with temporal and spatial constraints to be accomplished by the team.  The goal is to optimally schedule the drones in order to cover the filming tasks (see~\cite{capitan}, \cite{caraballo2020autonomous},  \cite{alcantara2021optimal}, where this optimization problem has been considered).

	\subsection{Problem statement}
	Consider a scenario in which an outdoor event is to be filmed by a set of drones. In our model we assume that all drones fly at unit speed and start at a point $p*$
	in the plane called the \emph{base}.
	The production director specifies certain locations and time intervals at
	which the filming of several scenes is desired. We represent the input as a set $F$ of $n$ tuples $(p_i,I_i)$ with $1 \le i \le n$, where $p_i$ is a point in space
	and $I_i$ is a time interval.
	We call $F$ the \emph{film plan}, and each $(p_i,I_i)$ 
	a \emph{scene}. A scene $(p_i,I_i)$, or part of it, can be filmed by
	one or multiple drones located at $p_i$ during (part of) the time interval $I_i$. 
	A \emph{flight plan} $P$ is a sequence of tuples $(q_1,J_1),\dots,(q_m,J_m)$ such that for every $j$, $q_j$ is equal to some
	$p_i$ and $J_j \subseteq I_i$. The flight plan is assumed to be realizable by a drone starting
	at the base. The goal is to assign flight plans
	to all drones in order to film as much as possible of the film plan. The \emph{filming time}
	of a flight plan assignment $M$ is the sum of the lengths of the subintervals of $I_i$ covered by the flight plans. Formally, it is defined

	In this paper we study the following algorithmic problems in the above scenario.
	\begin{problem}\label{prob:one_drone}
		Find a flight plan maximizing the filming time for a single drone.
	\end{problem}
	
	\begin{problem}\label{prob:maxtime}
		Find a flight plan assignment maximizing the filming time for $k\geq 2$ drones.
	\end{problem}
	
	\begin{problem}\label{prob:mindrones}
		Find the minimum number of drones needed and the corresponding flight plan assignment to capture the complete film plan. 
	\end{problem}

	Typically, drones have limited battery endurance and periodically return to a base station to recharge or change batteries.
	Let $L>0$ be a real number and assume that each drone can fly for time at most $L$ before it must be at the base for a battery change. 
	We call $L$ the \emph{battery life}. 
	In our model, a battery change is assumed to be instantaneous, and the drone can resume its flight plan
	immediately after arriving at the base. The drone can also wait at the base for an arbitrary amount of time while not consuming its battery life.

	\subsection{Our results}
	In this paper, we present the following results.
	In the case of unlimited battery life, Problem~\ref{prob:one_drone} can be solved in $O(n^{5/3}(\log n)^c+|E|)$  time  for $n$ time intervals, where $|E|$ is the size of the edge set of a directed acyclic graph on $n+1$ vertices that we construct later for modeling the problem and $c$ is a constant. Note that $|E|$ is quadratic in the worst case but is linear for a realistic input for a cycling sports event~\cite{capitan}.
	For the general case, when $k$ drones are available, we show how to solve Problem~\ref{prob:maxtime} in $O(n^2(\log n+k) +n|E|)$ time, while Problem~\ref{prob:mindrones} can be solved in $O(n^{5/3}(\log n)^c+\sqrt{n}|E'|)$ time, where $E'$ is the edge set of a graph on $n+1$ vertices with $|E'|<|E|$.
	All according proofs are constructive in the sense that they also provide a flight plan that attains the computed maximum time/minimum number of drones.

	The case of limited battery life is more challenging. Note that the complexity of an explicit flight plan not only depends on the number of intervals, but also on the ratio between the total time $T$ of the film plan and the battery life $L$. 
	We show that Problem~\ref{prob:one_drone} 
	can still be solved in polynomial time by augmenting the drone's model. 
	However, the general case for $k$ drones, Problem~\ref{prob:maxtime}, is shown to be NP-hard in \cite{diaz2024filming}. Consequently, Problem \ref{prob:mindrones} with limited battery endurance is also NP-Hard.
	
	\subsection{Related work}
	Task allocation problems represent a fundamental challenge at the intersection of robotics, computer science and operations research
	\cite{aziz2022task}. 
	Monitoring tasks and continuous observation may require the deployment of multiple heterogeneous drones to stationary positions, where they hover for extended periods. For instance, in \cite{di2016modelling}, the authors formulate optimization models in which a predefined set of objects must remain within the sensor range of at least one drone. Each object requires monitoring for a specified duration; if a drone lacks sufficient energy to meet this requirement, it returns to the depot, and a replacement drone assumes its surveillance position. The optimization objectives include minimizing both the number of drones deployed and the total energy consumption across the fleet.
	A special case occurs when task processing times significantly exceed travel times. Here, routing for multiple locations can be modeled as a scheduling problem. For example, in \cite{caraballo2017block}, drones equipped with robotic arms perform assembly tasks such as bridge construction, where the objective is to allocate tasks among drones to minimize the makespan (i.e., the maximum completion time).
	Centralized and decentralized approaches have been proposed to address allocation in robotics. In~\cite{kartal2016monte}, a centralized algorithm based on Monte Carlo Tree Search is presented for multirobot task allocation. 
	Another interesting work can be found in~\cite{jones2011time}, where both centralized and decentralized methods are proposed to deal with disaster management. The decentralized version uses heuristic auctions and opportunistic path planning, whereas the centralized version uses a genetic algorithm that provides higher quality solutions, but at substantially greater computational cost.
	
	A similar problem to the one addressed in this paper is the Vehicle Routing Problem with Time Windows (VRPTW), well-known in Operations Research. VRPTW is the problem of finding  a set of routes for a given \textit{fleet of vehicles} with equal \textit{capacity}, such that the demand of the entire \textit{set of customers} is satisfied within their given \textit{time windows}. Each of the vehicles has to start and end its tour at a fixed \textit{depot}. Each of the customers has a fixed demand and a given time interval, during which they wish to be visited by one of the vehicles, and their entire demand must be satisfied in a single visit. The goal is to minimize the total distance traveled.
	The VRPTW is a generalization of the classic Vehicle routing problem (VRP), with the difference that the time windows are restricted. A detailed description and review of the literature can be found in \cite{kallehauge2005vehicle,toth2014vehicle}, while some latest advances on this topic are given in \cite{liu2023systematic}.

	The key difference between the VRPTW and our problem lies in the fact that, in our case, the drone fleet is not required to fulfill the entire demand, understood as the filming of all planned scenes. This is due to inherent temporal constraints. Specifically, once a drone completes filming a scene at a designated location, it may lack sufficient time to travel to and capture another scene due to overlapping schedules. Therefore, the objective of the model extends beyond merely optimizing the routing; instead, it aims to maximize the total effective recording time, even if this entails omitting certain scenes.
	To our knowledge,
	the optimization problems stated in this paper were introduced in \cite{caraballo2020autonomous}. Although that paper proposed an approximation approach for Problem 2 (termed the Cycling Filming Problem, CFP), the computational complexity of the unrestricted version (without battery constraints) remained unresolved. As previously mentioned, the recent work  \cite{diaz2024filming} has established that this problem is NP-hard when accounting for limited battery endurance constraints. In this work, we complete this theoretical characterization by:
	\begin{enumerate}
		\item Proving polynomial-time solvability for drone teams under unbounded battery assumptions (see Section~\ref{sec:unlimited}).
		\item Demonstrating that this complexity bound persists for a single drone with limited battery endurance  under augmented computational models (see Section~\ref{sec:limited_battery}).
		
	\end{enumerate}

\section{Unlimited battery life}\label{sec:unlimited}
	
	In this section, we consider the scenario in which drones do not need to recharge their batteries. We first state a result, Lemma~\ref{lem:end_of_interval}, that allows us to discretize the solution space for 
	Problems~\ref{prob:one_drone},~\ref{prob:maxtime}, and~\ref{prob:mindrones} in this setting.
	The intuition behind the lemma is that in an optimal solution, there is no reason for a drone at a point $p_i$ to leave its current filming position before the corresponding interval $I_i$ ends. Moreover, there is no reason
	for two drones to film at the same location at the same time.
	The proof of Lemma~\ref{lem:end_of_interval} is technical and involves implementing two specific
	operations on the flight plans, which we will call the \emph{shifting} operation and the \emph{swapping} operation. We give an intuitive explanation for both operations.

	\textbf{The shifting operation}: Let $P:=(q_1,J_1),\dots,(q_m,J_m)$ be a flight plan, $t$ a real number, and $1 \le i \le m$.
	Informally, our first operation is to wait an additional time $t$ to leave the point $q_i$, thus arriving at subsequent intervals at later times.  
	We formalize this operation in the following way:
	Let $[a,b]$ be a time interval and define
	\begin{eqnarray}
		[a,b]\rightarrow t & := & [a,b+t], \nonumber \\
		t \rightarrow [a,b] & := &
		\begin{cases}
			[a,b] & \text{if } t \le 0  \quad \\
			[a+t,b] & \text{if }  0 < t < b-a, \\
			\emptyset & \text{if } t \ge b-a.
		\end{cases} \nonumber
	\end{eqnarray}
	Let $
	P':= ( q_1,J_1),\dots,(q_{i-1},J_{i-1}),(q_{i},J_i \rightarrow t), (q_{i+1}, t \rightarrow J_{i+1}) , (q_{i+2}, (t-|J_{i+1}|) \rightarrow |J_{i+2}|), \\ (q_{i+3},( t-|J_{i+1}|-|J_{i+2}|) \rightarrow J_{i+3}), \dots, (q_m, (t-\sum_{j=i+1}^{m-1}|J_j|) \rightarrow J_m).$	
	
\begin{figure}[ht]
		\centering
		\begin{subfigure}{.45\textwidth}
			\centering
			\includegraphics[page=1, height=.35\textwidth]{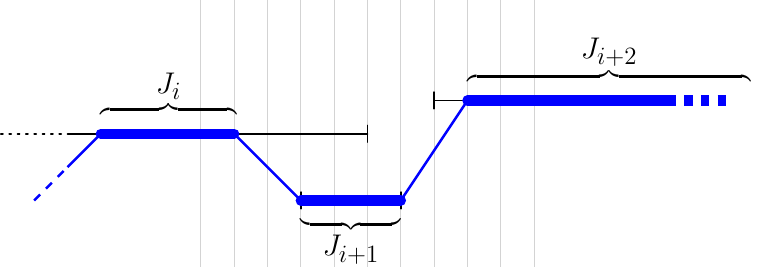}
		\end{subfigure}%
		\begin{subfigure}{.45\textwidth}
			\centering
			\includegraphics[page=2, height=.4\textwidth]{shifting.pdf}
		\end{subfigure}%
		\caption{Example of a shifting operation.}
		\label{fig:shifting}
	\end{figure}

	Let $P''$ be the flight plan obtained from $P'$ by removing every tuple whose time interval is empty. 
	We call $P''$ the flight plan obtained from $P$ by \emph{shifting $P$ at interval $J_i$ by time $t$}; Figure~\ref{fig:shifting} illustrates, on the left side, the flight plan  $P:=\dots, \left (q_i,[a_i,b_i]\right ), \left (q_{i+1},[a_{i+1},b_{i+1}]\right ),  \left (q_{i+2},[a_{i+2},b_{i+2}]\right ), \dots$, and on the right side, the flight plan after the shifting operation, $$P^{''}:=\dots, \left (q_i,[a_i,b_i +4]\right ),   \left (q_{i+2},[a_{i+2}+1,b_{i+2}]\right ), \dots$$

	Our second operation involves two drones that coincide at some point $p_i$ at the same time.
	Informally, it 
	consists of drones swapping flight plans at the point of
	contact. 
	
\begin{figure}[ht]
		\centering
		\begin{subfigure}{.5\textwidth}
			\includegraphics[page=1, height=.39\textwidth]{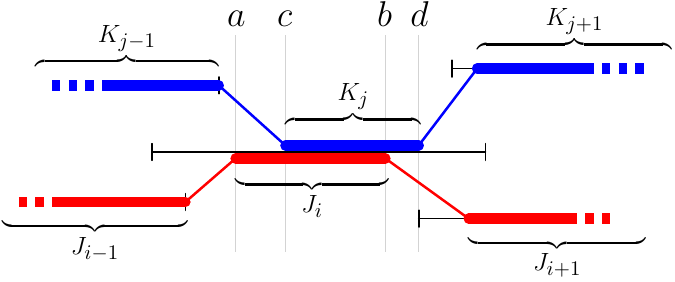}
		\end{subfigure}%
		\begin{subfigure}{.45\textwidth}
			\includegraphics[page=2, height=.39\textwidth]{swapping.pdf}
		\end{subfigure}%
		\caption{Example of a swapping operation.}
		\label{fig:swapping}
	\end{figure}

	\textbf{The swapping operation:} Let $P_1 :  =(q_1,J_1),\dots,(q_m,J_m)$ and $P_2 : =(r_1,K_1),\dots,(r_s,K_s)$ be two flight plans such that for some pair of indices
	$1 \le i \le m$ and  $1 \le j \le s$ the following holds.
	The point $q_i$ equals the point $r_j$ and the
	end of the interval $J_i:=[a,b]$ is contained in the interval $K_j:=[c,d]$ (that is, $c \leq b \leq d$).
	We call the operation of  replacing $P_1$ and $P_2$ with the flight plans
	\begin{eqnarray}
		P_1' &:= &
		\begin{cases}
			(q_1,J_1),\dots,(q_{i-1},J_{i-1}), (q_{i},[a,d]), (r_{j+1}, K_{j+1} ),\dots, (r_s,K_s) & \text{if } a < c,  \nonumber \\
			(q_1,J_1),\dots,(q_{i-1},J_{i-1}), (q_{i+1}, J_{i+1} ),\dots, (q_m,J_m) & \text{if } a \ge c. \nonumber
		\end{cases}
	\end{eqnarray}
	
	\begin{eqnarray}
		P_2' &:= &
		\begin{cases}
			(r_1,K_1),\dots,(r_{j-1},K_{j-1}), (q_{i+1}, J_{i+1} ),\dots, (q_m,J_m) & \text{if } a < c,  \nonumber \\
			P_2 & \text{if } a \ge c. \nonumber \\
		\end{cases}
	\end{eqnarray}
	\emph{swapping $P_1$ with $P_2$ at interval $J_i$}; see Figure \ref{fig:swapping}. 	
	
	Note that a swapping operation removes exactly one coincidence of two drones at the same film location at the same time.  
	Additionally, any shifting or swapping operation maintains both the realizability and the total filming time of the involved flight plan(s).

	\begin{lemma}\label{lem:end_of_interval}
		For every film plan there exists a flight plan assignment of maximum filming time where 
		\begin{itemize}
			\item[1)] no drone leaves a point $p_i$ before the interval $I_i$ ends; and
			\item[2)] no two drones are at the same point $p_i$ at the same time.
		\end{itemize}
	\end{lemma}
	
	\begin{proof}
		
		Let $M$ be a flight plan assignment with maximum filming time. We apply swapping operations
		to $M$ until we obtain a flight plan $M_1$ of the maximum filming time that
		satisfies $2)$. 
		
		If $M_1$ fulfills $1)$ we are done. Otherwise, 
		some drone leaves a film location $p_i$ before its time interval ends and before the next drone, if any, arrives at $p_i$. Then, shift those flight plans at those intervals until the arrival of the next drone, if any, or until the end of the corresponding film interval. Notice that these shifting operations result in a new assignment $M_2$ fulfilling the following: \emph{every film location $p_i$ visited by a drone is continuously filmed by one or more drones since the first instant is visited until its time interval ends}.
		
		If $M_2$ results in the visit of film locations by single drones, then we are done because $M_2$ would fulfill $1)$ and $2)$. Otherwise, $M_2$ results in a film location $p_i$ with a time interval $I_i$ visited by more than one drone, that is, there exists a time $t\in I_i$ such that the drone filming at $p_i$ just before $t$ is replaced by another at time $t$. Each of these replacements can be removed by a swapping operation on the involved flight plans. After these swapping operations, we get a flight plan assignment $M_3$ that fulfills $1)$ and $2)$.
	\end{proof}
	
	By Lemma~\ref{lem:end_of_interval}, we may assume that in an optimal solution to Problems~\ref{prob:one_drone},~\ref{prob:maxtime}, or ~\ref{prob:mindrones} a drone never leaves a point $p_i$ before the interval $I_i$ ends. We can use this property to translate these problems
	into problems of covering directed weighted acyclic graphs with directed paths. We construct a directed graph $G=(V,E)$ as follows. The set of vertices comprises $p*$ along with the points $p_i$; $(p_i,p_{i'})$ is an edge in $E$ whenever a drone at a point $p_i$ can leave at the end of $I_i$ and arrive at $p_{i'}$ at a time $t \in I_{i'}:=[a,b]$.
	In such a case, $(p_i,p_{i'})$ is assigned a weight equal to $b-t$.
	Every $(p*,p_i)$ is an edge in $E$ with weight $|I_i|$.
	Due to geographical and time constraints, not all pairs $(p_i,p_{i'})$ might be edges of $E$. We can compute $E$ efficiently.

	\begin{lemma}\label{lem:|E|}
		$E$ can be computed in $O(n^{5/3}(\log n)^c+|E|)$ time, where $c>0$ is a constant.
	\end{lemma}
	\begin{proof}
		We add time as a third dimension so that the point $(x_1,y_1,t_1) \in \mathbb{R}^3$ represents the point $(x_1,y_1)$ in the plane at time $t_1$.
		A point $(x_2,y_2)$ in the plane can be reached at or before time $t_2 \ge t_1$ by a drone leaving $(x_1,y_1)$  at time $t_1$ and flying at constant unit speed if and only if
		\begin{equation} \label{equ:distance}
			(x_1-x_2)^2+(y_1-y_2)^2 \le (t_1-t_2)^2.
		\end{equation}
		We translate this condition into a halfspace reporting problem in $\mathbb{R}^d$ as follows. Map every point $(x,y,t) \in \mathbb{R}^3$ to the point $(x,y,t,x^2,y^2,t^2) \in \mathbb{R}^{6}$. Thus, 
		condition (\ref{equ:distance}) is equivalent to the point
		$(x_2,y_2,t_2,x_2^2,y_2^2,t_2^2)$ being in the halfspace
		\[\left \{(z_1,z_2,z_3,z_4,z_5,z_6) \in \mathbb{R}^6: (-2x_1)z_1+(-2y_1)z_2+(2t_1)z_3+z_4+z_5-z_6+(x_1^2+y_1^2-t_1^2) \le 0 \right\}.\]
		
		Matou\v{s}ek~\cite{range_rep} showed that given a set of $n$ points in $\mathbb{R}^d$, the range reporting problem can be solved
		with $O(n \log n)$ preprocessing time, $O(n \log \log n)$ space, and $O(n^{1-1/\lfloor d/2\rfloor}(\log n)^c+r)$ query time, where
		$c>0$ is a constant depending only on $d$ and $r$ is the number of reported points. Thus, in our case we have
		$O(n^{2/3} (\log n)^c+r)$ query time. After preprocessing, for a given $p_i$, the set $E_i$ of outgoing edges can be computed
		in $O(n^{2/3}(\log n)^c+|E_i|)$ time. The result follows.
	\end{proof}
	
	According to Lemma~\ref{lem:end_of_interval}, a flight plan for a drone that maximizes the filming time corresponds to a directed path starting at $p*$ of maximum weight. Since $G$ is acyclic, this can be computed from $G$ in $O(|E|+n)$ time by first doing a topological sort of $G$ and then finding the desired path via dynamic programming.
	This solves Problem~\ref{prob:one_drone} and yields the following theorem.
	
	\begin{theorem}
		Problem~\ref{prob:one_drone} with unlimited battery life can be solved in $O(n^{5/3}(\log n)^c+|E|)$ time, where $c>0$ is a constant.
	\end{theorem}
	
	Suppose that $k\ge 2$ drones are available. By Lemma~\ref{lem:end_of_interval}, a flight plan assignment for these drones that maximizes
	the filming time corresponds to a set of $k$ internally disjoint paths of $G$,  all starting at $p*$ and maximizing the sum of its weights. It is known that the problem of finding $k$ disjoint paths of maximum weight all starting at a given vertex in a general directed graph is NP-complete~\cite{kpaths}. However, since $G$ is acyclic, we can prove the following result.

	\begin{theorem}
		Problem~\ref{prob:maxtime} with unlimited battery life can be solved in $O(n^2(\log n+k) +n|E|)$ time.
	\end{theorem}
	
	\begin{proof}
		We translate this problem to the problem of finding a maximum weight matching in a weighted bipartite graph $H$. For every point $p_i$, we add two vertices $p_i^{-}$ and $p_i^{+}$ to $H$. We further add vertices $s_1,\dots,s_k$ and $t_1,\dots,t_k$ to $H$.
		We add the following edges to $H$. For every $1 \le i \le k$ and $1 \le j \le n$, we add the edge $(s_i,p_j^{-})$ with weight $|I_j|$. For every $1 \le i \le n$, we add the
		edge $(p_i^{+},p_i^{-})$ with weight zero. For every $1 \le i \le k$ and  $1 \le j \le n$,
		we add the edge $(p_i^+,t_j)$ with weight  zero. For every $1 \le i \le k$ we add the
		edge $(s_i,t_i)$ with weight  zero. Finally, for every edge $(p_i,p_{j})$ of $G$, we add the edge	 $(p_{i}^{+},p_{j}^{-})$ with the same weight as $(p_i,p_j)$.
		
		There is a one-to-one correspondence between the perfect matchings of $H$ and the sets of $k$ internally
		vertex disjoint paths of $G$ starting at $p*$.
		Let $S:=\{P_1,\dots,P_k\}$ be such a set of paths. Let $W$ be the sum
		of the weights of the paths in $S$. We construct a perfect matching $M_S$ of $H$ as follows.
		If $(p*,p_j)$ is an edge of $P_i$ then we add the edge $(s_i,p_j^{-})$ to $M_S$. If $(p_i,p_j)$ is
		an edge of some path in $S$ then we add the edge $(p_i^{+},p_j^{-})$ to $M_S$. If $p_j$
		is the last vertex of $P_i$ then we add the edge $(p_{j}^{+},t_i)$. If $P_i$ consists of only $p*$ then we add the edge
		$(s_i,t_i)$. Finally if $p_i$ is not visited by any drone then we add the edge $(p_i^+,p_i^-)$.
		Note that the weight of $M_S$ is  $W$.
		
		Conversely, let $M$ be a perfect matching of $H$ with weight  $W$. Let $G'$ be the subgraph of $G$ with the following edges.
		If $(p_i^+,p_j^{-})$ is an edge of $M$ and $i \neq j$, then $(p_i,p_j)$ is an edge of $G'$. If $(s_i,p_j^-)$ is an edge of $M$ then $(p*,p_j)$ is an edge of $G'$. Since $M$ is a perfect matching, $G'$ can be decomposed
		into $P_1,\dots,P_{k'}$ ($k'\le k$) internally disjoint paths all starting at $p*$. If $k'=k$ let $S_M:=\{P_1,\dots,P_{k'}\}$;
		if $k'<k$ let $S_M:=\{P_1,\dots,P_{k'}, Q_1,\dots,Q_{k-k'}\}$,
		where $Q_i$ consists of only the vertex $p*$. Note that $S_M$ is a set of $k$ internally disjoint paths of $G$, all of starting
		at $p*$, whose weights sum up to $W$.
		Therefore, it is sufficient to find a maximum weight matching in $H$. This can be done in
		$O \left ( |V(H)|^2\log |V(H)| +|V(H)||E(H)| \right )$ time~\cite{maxmatching}.
		This concludes the proof of the theorem.
	\end{proof}
	
	Now, let $G'=(V,E')$ be the following subgraph of $G$. The set $E'$ is the subset of $E$ of the edges $(p*,p_{i'})$ and the edges $(p_i,p_{i'})$ of weight equal to $|I_{i'}|$. This corresponds to the cases where a drone at $p_i$ leaving when $I_i$ ends can arrive at $p_{i'}$ just when $I_{i'}$ starts.
	Similarly to Lemma~\ref{lem:|E|}, $E'$ can be computed in $O(n^{5/3}(\log n)^c+|E'|)$.
	By Lemma~\ref{lem:end_of_interval}  an optimal solution to Problem~\ref{prob:mindrones} corresponds to a set of minimum
	cardinality of vertex disjoint paths that covers every vertex of $G'$. This set is called \emph{minimum path cover}.
	The problem of finding a minimum path cover for directed graphs is NP-hard.
	However, if the digraph is acyclic, then in a similar way to the proof of Theorem~\ref{prob:maxtime}, this problem can be
	reduced to the problem of finding a maximum cardinality matching in a bipartite graph~\cite{pathcover}. Thus, by using  Hopcroft and Karp~\cite{max_matching}
	$O((n+m)\sqrt{n})$ time algorithm for finding a maximum cardinality matching in a bipartite graph with $n$ vertices and $m$ edges.  Hence, we obtain:

	\begin{theorem}
		Problem~\ref{prob:mindrones} with unlimited battery life can be solved in $O(n^{5/3}(\log n)^c+\sqrt{n}|E|)$ time.
	\end{theorem}
	
	\section{Limited battery life for a single drone}\label{sec:limited_battery}

	With a bounded battery for each drone, the problem of selecting and scheduling drones optimally to shoot the provided time intervals is computationally challenging problem. It is not difficult to build an example for two drones in which, for an optimal solution, the leave time for a drone is not necessarily the end of an interval. This problem has recently been shown to be NP-hard \cite{diaz2024filming}.
	In this section, we consider the problem for a single drone with a limited battery life $L$ and prove that it is solvable in polynomial time.
	In this operational scenario, the drone is required 
	to return to the base for battery replacement at intervals not exceeding $L$ time units.
	This can be represented in a flight plan by tuples of the form $(p*,J_j)$. 
	We assume that the battery change is instantaneous; therefore, a time interval $J_j$ at the base can consist of a single instant. However, it may be convenient for a drone to wait at the base before resuming the flight, in which case $|J_j|>0$.
	Clearly, in any valid flight plan, the intervals for any two distinct drones must be disjoint: $J_j \cap J_{j'} = \emptyset$, for all $j\neq j'$.
	Let $T=|\bigcup_{i=1}^n I_i |$ be the total time in the scenario. 
	We call the movement of a drone from the base station and back again a \emph{round}.
	Note that the number of rounds of a flight plan of maximum filming time for one drone
	could be $\lfloor T/L \rfloor$, which might be exponential in~$n$. 
	
\begin{figure}[ht]
		\centering
		\includegraphics[width=\textwidth]{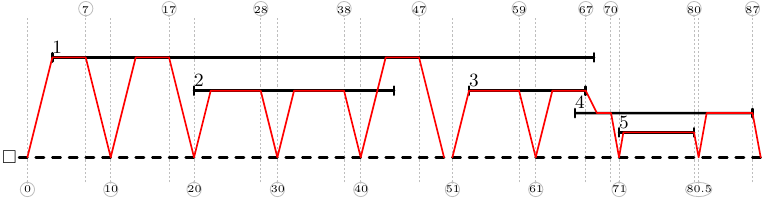}
		\caption{Scenario in the time-space plane with 5 scenes represented by solid black lines. The dashed black line represents the base. The red solid stroke represents the drone's movement along the optimal trajectory.  The battery lasts 10 units of time. Closed in gray circles are the time instants associated to the drone's moves.}\label{sol-example}
	\end{figure}

	Figure~\ref{sol-example} illustrates an example scenario in which a drone executes an optimal solution for five scenes $(p_1,[3,67.5]),(p_2,[20,43.5]), (p_3,[53,67]), (p_4,[66.5,87]),(p_5,[71,80.5])$ and the base location $p^*$ is represented with a time line.
	The associated flight plan is \begin{eqnarray*}
		P & := & \left(p*, 0\right),  \left(p_1, [3,7] \right),  \, \left(p*, 10\right), \left(p_1, [13,17] \right),  \left(p*, 20\right), \left(p_2, [22,28] \right), \left(p*, 30\right), \left(p_2, [32, 38]  \right), \\
		& & \left(p*, 40\right), \left(p_1, [43,47] \right), \left(p*, [50,51]\right), \left(p_3, [53, 59]  \right),\left(p*, 61\right), \left(p_3, [63, 67] \right), 
		\left(p_4, [67.5, 70]  \right), \\
		& &
		\left(p*, 71\right),  \left(p_5, [71.5, 80]  \right),  \left(p*, 80.5  \right),
		\left(p_4, [81.5, 87]  \right), \left(p*, 88  \right).
	\end{eqnarray*}
	
	As in the unlimited battery case, we can discretize the solution space.
	The following result can be easily proven by borrowing ideas from the previously introduced \emph{shifting} operation in the proof of Lemma~\ref{lem:end_of_interval}.

	\begin{lemma}\label{obs:one_drone}
		For every film plan, there exists a flight plan of maximum filming time for one drone with limited battery life   where:
		\begin{itemize}
			\item[1)]   If $(p_i,J_j)$ and $(p_{i'},J_{j+1})$ are consecutive tuples in the flight plan, then the end of $J_j$ is equal to the end  of  $I_i$.
			
			\item[2)] If $(p*,J_j)$ and $(p_i,J_{j+1})$ are consecutive tuples in the flight plan and $|J_j|>0$, then
			the beginning of $J_{j+1}$ is equal to the beginning of  $I_i$.
			
			\item[3)] If $(p_i,J_j)$ and $(p*,J_{j+1})$ are consecutive tuples in the flight plan, then the end of $J_j$ is equal to the end of $I_i$ or the drone is running out of battery at the end of $J_j$.
			
		\end{itemize}
	\end{lemma}

	Lemma~\ref{obs:one_drone} implies that the set of theoretically relevant event-times for some optimal solution is discrete rather than continuous. Consequently, we have: 
	\begin{statement}
		An optimal solution holds the following properties:\begin{enumerate}
			\item The robot only leaves a filming point $p_i$ because:
			\begin{itemize}
				\item it reaches the end of $I_i$ and then goes to the base station or to another filming position $p_{i'}$; or
				\item it is running out of battery and goes directly to the base station.
			\end{itemize}
			\item The robot leaves the base station 
			\begin{itemize}
				\item immediately after landing and replacing the battery and goes to a filming position; or
				\item after waiting for some time and then leaves the base to arrive at a filming position $p_i$ exactly when the interval $I_i$ starts.
			\end{itemize} 
		\end{enumerate}
		
	\end{statement}

	\subsection{Round and multi-round}
	
	A \emph{round} of a flight plan $P$ can be denoted by $(t,t')$  and can be codified as a subsequence of $P$ that begins when the drone leaves the base at time $t$ and ends when it returns to the base at time $t'$. Clearly, $t'-t\leq L$. In case $t'-t=L$, we say that the round is \emph{maximum}, that is, the drone left the last filming position in the round because it ran out of battery. The flight plan shown in Figure~\ref{sol-example} is shaped by nine rounds. When notating the flight plan tuples in a round we discard the ones on the base station ($p*$), for example, rounds $(20, 30)$, $(40, 50)$ and $(61, 71)$ contain tuples $\{(p_2, [22, 28])\}$, $\{(p_1, [43,47])\}$ and $\{(p_3, [63, 67]),(p_4, [67.5, 70])\}$, respectively. From Lemma~\ref{obs:one_drone}, it is possible to deduce that there exists a flight plan with a maximum filming time where all rounds are maximum, except maybe those where the last visited position is abandoned at the end of its time interval.
	
	\begin{lemma}\label{obs:changing_position}
		For every film plan, there exists a flight plan of maximum filming time for one drone with limited battery life such that every two consecutive rounds $(t',t)$ and $(t, t'')$, each of maximum duration and visiting one filming position per round, visit the same position unless one of the following conditions holds: 
		\begin{itemize}
			\item The second round $(t, t'')$ cannot be completed at the first visited position because its time interval ends too soon. Specifically, the end time of the time interval for the first visited position, plus the travel time to the base station, is earlier than $t''$.
			\item The first round $(t', t)$ cannot be executed at the second visited position because its time interval starts too late. Specifically, the start time for the first round, $t'$, plus the travel time from the base station to the second position, is earlier than the start time of the time interval for the second position.
		\end{itemize} 
	\end{lemma}
	\begin{proof}
		We prove this by contradiction.   
		Let $(p_i, J_j)$ and $(p_{i'}, J_{j'})$ be the tuples contained in rounds $(t',t)$ and $(t, t'')$, respectively. 
		Let $d$ and $d'$ be the travel time from the base station, $p*$, to $p_i$ and $p_{i'}$, respectively.
		Suppose that both rounds $(t',t)$ and $(t, t'')$ are feasible at positions $p_i$ and $p_{i'}$. Specifically: \begin{itemize}
			\item the start times of $I_i$ and $I_{i'}$ are earlier than or equal to $t'+d$ and $t'+d'$, respectively, and
			\item the end times of $I_i$ and $I_{i'}$ are later than or equal to $t''-d$ and $t''-d'$, respectively.
		\end{itemize} 
		Now consider the following cases:
		\begin{itemize}
			\item $d\leq d'$, then the flight plan obtained by replacing $p_{i'}$ by $p_i$ in the second round has at least the same filming time as the original flight plan.
			\item $d>d'$, then the flight plan obtained by replacing $p_i$ by $p_{i'}$ in the first round has at least the same filming time as the original flight plan.
		\end{itemize}
		In both cases, replacing one filming position with the other does not decrease the filming time. This contradicts the assumption that two distinct positions $p_i$ and $p_{i'}$ are visited in consecutive rounds of maximum duration. Therefore, it is possible to construct a flight plan of maximum filming time visiting the same position in both rounds $(t',t)$ and $(t,t'')$.
	\end{proof}
	
	We define a \emph{multi-round} as a maximal sequence of consecutive rounds (with no time spent at the base station) where all rounds are maximum except maybe the last. The flight plan shown in Figure~\ref{sol-example} has three multi-rounds: the first one from 0 to 50, the second one from 51 to 80.5 and the last one from 80.5 to 88.

	Lemmas \ref{obs:one_drone} and \ref{obs:changing_position} come to say that there exists a flight plan with maximum filming time where in every multi-round the drone keeps visiting the same position when possible in consecutive rounds, and it may change to a different position (directly or after visiting the base station) only if the time-interval of the position being visited finishes (or it is about to finish), or if the time-interval of a different position starts. As a consequence, the change from one filming position to another occurs in a radius neighborhood $L$ from the ends of the time-intervals.

	From Lemmas \ref{obs:one_drone} and \ref{obs:changing_position} we can deduce that: 
	\begin{lemma}\label{obs:multi-round-ends}
		For every film plan, there exists a flight plan of maximum filming time for one drone with limited battery life where each multi-round starts in one of the following options: 
		\begin{itemize}
			\item The first visited filming position is reached at the beginning of its time-interval. Specifically, it starts at time $t-d$ where $t$ is the starting time of the time-interval of the first visited position $p_i$ and $d$ is the travel time from $p*$ to $p_i$,
			\item The first visited filming position is reached after the beginning of its time-interval. Specifically, it starts immediately after another multi-round that finishes with a non-maximum round at the end of a time-interval, that is, at time $t+d$, where $t$ is the ending time of the time-interval of the last visited position $p_i$ in the previous round and $d$ is the travel time from $p_i$ to $p*$,
		\end{itemize} 
		and finishes in one of the following options:
		\begin{itemize}
			\item The multi-round ends leaving the last visited position $p_i$ at the end of its time interval $t$. Then, the end time of the multi-round is $t+d$,where $d$ is the travel time from $p_i$ to $p*$. In this case, the last round may be non maximum.
			\item The multi-round ends leaving the last visited position $p_i$ before the end of its time interval $t$. In this case, the last round is always maximum and the next multi-round (if any) starts after waiting some time at the base station. There are two sub-cases:
			\begin{itemize}
				\item It is not possible to run another round in $p_i$ because its time-interval $I_i$ is about to finish. Specifically, the end time of the multi-round is $t_0+kL\geq t-d$, where $t_0$ is the start time of the multi-round, $k$ the number of rounds (all are maximum), $t$ is the end time of the time-interval $I_i$ and $d$ is the travel time from $p_i$ to $p*$.
				\item It is not possible to run another round in $p_i$ before the beginning of the next multi-round that starts reaching a position $p_{i'}$ at the beginning of its time-interval $I_{i'}$. Specifically, the end time of the multi-round is $t_0+kL\geq t-d'-2d$, where $t_0$ is the start time of the multi-round, $k$ is the number of rounds (all are maximum), $t$ is the start time of the time-interval $I_{i'}$, $d$ is the travel time from $p_i$ to $p*$ and $d'$ is the travel time from $p*$ to $p_{i'}$.
			\end{itemize}
		\end{itemize} 
	\end{lemma}

	From Lemma~\ref{obs:multi-round-ends}, it is easy to deduce that the number of candidate pairs of starting time and ending time for the multi-rounds in a flight plan of maximum filming time is $O(n^2)$. However, the number of rounds or the number of movements of the drone in a flight plan of maximum filming time $T$ is $O(n+T/L)$. Notice that, if the filming time is large and battery endurance $L$ is small, then this could be exponential in $n$.
	Thus, any algorithm whose output is the sequence of drone's moves or the sequence of rounds, is not polynomial in the worst case.
	
	In what follows, we will present an augmented model of the drone that is capable of performing several movements (and rounds) with a single instruction.
	The augmented model provides a compact encoding, representing flight plans with potentially exponential complexity using only a polynomial number of instructions.
	
	\subsection{Augmenting the computational model of the drone} \label{sec:model}	
	
	Intuitively, based on Lemma~\ref{obs:changing_position}, it follows that the number of rounds can increase significantly if the input contains filming positions with very long time-intervals relative to the battery endurance. Such conditions will result in multi-rounds, with a large number of maximum rounds repeatedly visiting the same position. 
	Notice that by compressing these movements into single instructions, the resulting flight plan can be encoded in a sequence of size $O(n)$. This is because the number of movements between filming positions, via the base station or not, is $O(n)$ (Lemmas \ref{obs:one_drone} and \ref{obs:changing_position}).
	
	\vspace{.25cm}
	To compress these rounds, we endow the drone with the following capabilities:
	\begin{enumerate}
		\item The drone always knows its current position and the position of the base station.
		\item The drone always knows the status of its battery.
		\item Based on the above assumptions, the drone knows exactly when to depart toward the base station to recharge if it is at a filming position and running out of battery.
		\item The drone will continue visiting the last visited filming position until the time for the next instruction comes.
		\item If the last instruction moved the drone to the base station, it will remain there until the next instruction is issued.
	\end{enumerate}
	
	Then, the only instructions needed for encoding a flight plan are the following: \begin{itemize}
		\item $(t, p_i)$, ``go to $p_i$ at time $t$'' when starting the flight plan or when flying the drone to a position different from the last visited position. $t$ is the time in which the drone should depart toward $p_i$ from whatever place it is, i.e., a filming position or the base station.
		\item $(t, p*)$, ``go to $p*$ at time $t$'' which explicitly directs the drone to the base station. This occurs for two reasons: either the current time interval ends at time $t$, or the drone must recharge at time $t$ and remain at the base station until its next scheduled instruction.
	\end{itemize}
	
	Following this guidance, the flight plan shown in Figure~\ref{sol-example}
	can be encoded as:
	$$
	P  :=  \underbrace{\left(0, p_1\right),\left( 20, p_2\right), \left(40, p_1\right), \left(47, p* \right)}_{\text{multi-round 1}}, \underbrace{\left(51, p_3  \right), 
		\left(67, p_4  \right), 
		\left(71, p_5\right),  \left( 80, p* \right)} _{\text{multi-round 2}},
	\underbrace{ \left( 80.5, p_4  \right), \left(87, p*  \right)}_{\text{multi-round 3}}.
	$$
	
	We are ready to present the final result of this section:
	
	\begin{theorem}
		Problem~\ref{prob:one_drone} with limited battery life 
		can be solved in polynomial time.
	\end{theorem}
	\begin{proof}
		First, identify all pairs of starting and ending times for the candidate multi-rounds. This step takes $O(n^2)$ time (Lemma~\ref{obs:multi-round-ends}). 
		
		Next, for each candidate multi-round, compute its (partial) flight plan of maximum filming time. This can be accomplished in polynomial time using dynamic programming on the relevant events, which consist of the starting and ending times of the time-intervals contained within the multi-round (Lemmas \ref{obs:one_drone} and \ref{obs:changing_position}). Recall that the behavior between any consecutive pair of these events, $e_i$ and $e_{i+1}$, involves repeatedly visiting the last visited filming position. Then, the filming time between a pair of consecutive events can be easily computed by determining the number of realizable rounds between them.
		
		Finally, obtain a sequence of disjoint multi-rounds that maximize the filming time using dynamic programming. By concatenating their partial flight plans, we derive the final optimal flight plan.
	\end{proof}

	\section{Conclusions}
	
	In this work, we introduce and solve a novel optimization problem for planning optimal UAV team trajectories in aerial cinematography. A media director specifies filming tasks (scenes) as a set of location-tuples, each with associated start times and durations. Our objective is to compute an optimal UAV operation plan that maximizes the total filmed coverage time while satisfying all operational constraints.
	
	We prove that the problem can be solved in polynomial time for a team of drones under the assumption of unbounded battery life. Additionally, we solve the complementary optimization problem of determining the minimum drone fleet size required to completely cover all specified filming tasks in the production plan.
	Furthermore, we demonstrate that the problem remains polynomial-time solvable for a single drone when augmenting its computational model. 
	
	A natural direction for future research would be to incorporate the operational constraint that UAVs may only terminate tasks under two conditions: (1) battery depletion, or (2) successful task completion. This operational constraint could serve as the foundation for developing approximation algorithms for the multi-UAV scheduling problem with battery endurance limitations.

\section*{Data availability}
No data was used for the research described in the article.
%
\section*{Conflict of interest}
The authors declare that they have no conflict of interest.

\bibliographystyle{plain}
\bibliography{cycling}

@article{max_matching,
author = {Hopcroft, John E. and Karp, Richard M.},
title = {An {$n^{5/2}$} Algorithm for Maximum Matchings in Bipartite Graphs},
journal = {SIAM Journal on Computing},
volume = {2},
number = {4},
pages = {225-231},
year = {1973},
}

@article{range_rep,
title = {Reporting points in halfspaces},
journal = {Computational Geometry},
volume = {2},
number = {3},
pages = {169-186},
year = {1992},
issn = {0925-7721},
doi = {https://doi.org/10.1016/0925-7721(92)90006-E},
url = {https://www.sciencedirect.com/science/article/pii/092577219290006E},
author = {{Ji\v{r}\'{i} Matou\v{s}ek}},
}

@article{di2016modelling,
  title={Modelling the mobile target covering problem using flying drones},
  author={Di Puglia Pugliese, Luigi and Guerriero, Francesca and Zorbas, Dimitrios and Razafindralambo, Tahiry},
  journal={Optimization Letters},
  volume={10},
  pages={1021--1052},
  year={2016},
  publisher={Springer}
}

@article{caraballo2017block,
  title={The block-information-sharing strategy for task allocation: A case study for structure assembly with aerial robots},
  author={Caraballo, Luis Evaristo and D{\'\i}az-B{\'a}{\~n}ez, Jos{\'e} Miguel and Maza, Iv{\'a}n and Ollero, An{\'\i}bal},
  journal={European Journal of Operational Research},
  volume={260},
  number={2},
  pages={725--738},
  year={2017},
  publisher={Elsevier}
}

@article{diaz2024filming,
  title={Filming runners with drones is hard},
  author={D{\'\i}az-B{\'a}{\~n}ez, Jos{\'e}-Miguel and Fabila-Monroy, Ruy},
  journal={Theoretical Computer Science},
  pages={116129},
  year={2026},
  publisher={Elsevier}
}

@article{aziz2022task,
  title={Task allocation using a team of robots},
  author={Aziz, Haris and Pal, Arindam and Pourmiri, Ali and Ramezani, Fahimeh and Sims, Brendan},
  journal={Current Robotics Reports},
  volume={3},
  number={4},
  pages={227--238},
  year={2022},
  publisher={Springer}
}

@book{toth2014vehicle,
  title={Vehicle routing: problems, methods, and applications},
  author={Toth, Paolo and Vigo, Daniele},
  year={2014},
  publisher={SIAM}
}

@article{liu2023systematic,
  title={A systematic literature review of vehicle routing problems with time windows},
  author={Liu, Xiaobo and Chen, Yen-Lin and Por, Lip Yee and Ku, Chin Soon},
  journal={Sustainability},
  volume={15},
  number={15},
  pages={12004},
  year={2023},
  publisher={MDPI}
}

@book{kallehauge2005vehicle,
  title={Vehicle routing problem with time windows},
  author={Kallehauge, Brian and Larsen, Jesper and Madsen, Oli BG and Solomon, Marius M},
  year={2005},
  publisher={Springer}
}

@inproceedings{kartal2016monte,
  title={Monte Carlo tree search with branch and bound for multi-robot task allocation},
  author={Kartal, Bilal and Nunes, Ernesto and Godoy, Julio and Gini, Maria},
  booktitle={The IJCAI-16 workshop on autonomous mobile service robots},
  volume={33},
  year={2016}
}

@article{jones2011time,
  title={Time-extended multi-robot coordination for domains with intra-path constraints},
  author={Jones, E Gil and Dias, M Bernardine and Stentz, Anthony},
  journal={Autonomous robots},
  volume={30},
  pages={41--56},
  year={2011},
  publisher={Springer}
}

@article{jones2023path,
  title={Path-planning for unmanned aerial vehicles with environment complexity considerations: A survey},
  author={Jones, M. and Djahel, S. and Welsh, K.},
  journal={ACM Computing Surveys},
  volume={55},
  number={11},
  pages={1--39},
  year={2023},
  publisher={ACM New York, NY}
}

@article{alcantara2021optimal,
  title={Optimal trajectory planning for cinematography with multiple unmanned aerial vehicles},
  author={Alc{\'a}ntara, A. and Capit{\'a}n, J. and Cunha, R. and Ollero, A.},
  journal={Robotics and Autonomous Systems},
  volume={140},
  pages={103778},
  year={2021},
  publisher={Elsevier}
}

@inproceedings{caraballo2020autonomous,
  title={Autonomous planning for multiple aerial cinematographers},
  author={Caraballo, L.E. and Montes-Romero, A. and D{\'\i}az-B{\'a}{\~n}ez, J.M. and Capit{\'a}n, J. and Torres-Gonz{\'a}lez, A. and Ollero, A.},
  booktitle={2020 IEEE/RSJ International Conference on Intelligent Robots and Systems (IROS)},
  pages={1509--1515},
  year={2020},
  organization={IEEE}
}

@inproceedings{capitan,
  title={A multidrone approach for autonomous cinematography planning},
  author={Torres-Gonz{\'a}lez, A. and Capit{\'a}n, J. and Cunha, R. and Ollero, A. and Mademlis, I.},
  booktitle={Iberian Robotics Conference},
  pages={337--349},
  year={2017},
  organization={Springer}
}

@article{nunes2017,
  title={A taxonomy for task allocation problems with temporal and ordering constraints},
  author={Nunes, E. and Manner, M. and Mitiche, H. and Gini, M.},
  journal={Robotics and Autonomous Systems},
  volume={90},
  pages={55--70},
  year={2017},
  publisher={Elsevier}
}

@article{agatz2018optimization,
  title={Optimization approaches for the traveling salesman problem with drone},
  author={Agatz, N. and Bouman, P. and Schmidt, M.},
  journal={Transportation Science},
  volume={52},
  number={4},
  pages={965--981},
  year={2018},
  publisher={INFORMS}
}

@ARTICLE{uavSurveyCivilApp,
author={H. {Shakhatreh} and A. H. {Sawalmeh} and A. {Al-Fuqaha} and Z. {Dou} and E. {Almaita} and I. {Khalil} and N. S. {Othman} and A. {Khreishah} and M. {Guizani}},
journal={IEEE Access},
title={Unmanned Aerial Vehicles (UAVs): A Survey on Civil Applications and Key Research Challenges},
year={2019},
volume={7},
number={},
pages={48572-48634},
doi={10.1109/ACCESS.2019.2909530},
ISSN={2169-3536},
month={},}

@inproceedings{adbelhafiz2010vehicle,
  title={Vehicle routing problem instances: Application to multi-uav mission planning},
  author={Adbelhafiz, M. and Mostafa, A. and Girard, A.},
  booktitle={AIAA Guidance, Navigation, and Control Conference},
  pages={8435},
  year={2010}
}

@article{maxmatching,
  title={Fibonacci heaps and their uses in improved network optimization algorithms},
  author={Fredman, M. L and Tarjan, R. E.},
  journal={Journal of the ACM (JACM)},
  volume={34},
  number={3},
  pages={596--615},
  year={1987},
  publisher={ACM}
}

@article{pathcover,
 author = {Boesch, F. T. and Gimpel, J. F.},
 title = {Covering Points of a Digraph with Point-Disjoint Paths and Its Application to Code Optimization},
 journal = {J. ACM},
 issue_date = {April 1977},
 volume = {24},
 number = {2},
 month = apr,
 year = {1977},
 issn = {0004-5411},
 pages = {192--198},
 numpages = {7},
 url = {http://doi.acm.org/10.1145/322003.322005},
 doi = {10.1145/322003.322005},
 acmid = {322005},
 publisher = {ACM},
 address = {New York, NY, USA},
}

@incollection{kpaths,
  title={Maximum flows on disjoint paths},
  author={Naves, G. and Sonnerat, N. and Vetta, A.},
  booktitle={Approximation, Randomization, and Combinatorial Optimization. Algorithms and Techniques},
  pages={326--337},
  year={2010},
  publisher={Springer}
}

\end{document}